\documentclass[letterpaper]{article} \usepackage[preprint]{aaai2027}  \usepackage{times}  \usepackage{helvet}  \usepackage{courier}  \usepackage[hyphens]{url}  \usepackage{graphicx}    \usepackage{natbib}  \usepackage{caption}     

\graphicspath{{content/images/}}

\usepackage{multicol}
\usepackage{multirow}
\usepackage{subcaption}
\usepackage{tabularx}
\usepackage{booktabs}

\usepackage[most]{tcolorbox}  
\usepackage{mdframed}
\mdfdefinestyle{KeyTakeaway}{
    linecolor=black,
    outerlinewidth=1pt,
    roundcorner=10pt,
    innertopmargin=5pt,
    innerbottommargin=5pt,
    innerrightmargin=5pt,
    innerleftmargin=5pt,
}

\title{AI Assisted Personalized Yoga - Challenges and Opportunities for Improving Holistic Individual and Public Health}

\author{
    Biplav Srivastava\textsuperscript{\rm 1},
    Hari Prabhat Gupta\textsuperscript{\rm 2},
    Himanshu Sahu\textsuperscript{\rm 2},
    Mansi Dodiya\textsuperscript{\rm 2}, \\
    Raghava Mutharaju\textsuperscript{\rm 3}, 
    Bharath Muppasani\textsuperscript{\rm 1},
    Kishan Kumar\textsuperscript{\rm 2}
}
\affiliations{
    \textsuperscript{\rm 1}University of South Carolina, USA\\
    \textsuperscript{\rm 2}Indian Institute of Technology (BHU), Varanasi, India\\
    \textsuperscript{\rm 3}Mehta Family School of Data Science and AI, IIT Palakkad, India }

\begin{document}
\maketitle

\begin{abstract}
  In this  blue sky paper, we identify challenges and opportunities for AI researchers to make a significant impact in   healthcare with Yoga - a globally recognized practice that combines postures, breathing, and meditation for holistic well-being.  However,  discovering Yoga information and personalizing it to one's own needs remains challenging because practitioners must select, adapt, and substitute suitable items as their goals, abilities, and health conditions evolve. We frame personalized Yoga as an AI decision-support problem involving multimodal sensing, temporal activity modeling, safety-aware and privacy-preserving recommendation, and human-centered feedback. 
  Using Surya Namaskar (SN) as a case study, we identify key challenges in knowledge representation, personalization and evaluation.
We outline a multidisciplinary approach that integrates ontology, wearable and vision-based sensing, recommender systems, knowledge- and data- guided personalization, and HCI to support scalable individualized guidance, and  provide  resources (ontology, sensor data) that researchers can use and contribute to. 
  By treating Yoga personalization as a culturally grounded and safety-critical AI application, this work highlights opportunities for responsible systems that complement 
  human instruction.

\end{abstract}

\section{Introduction}
Healthcare has made great advances in helping humans live longer. However, it has primarily focused on post-facto care and its cost is increasing around the world. To control costs and improve lifelong care,  stakeholders have been exploring preventive care \cite{preventive-health-NBERw33738}. In this regard, Yoga has emerged as a viable option, especially for chronic conditions\cite{yoga-preventive-health}.

Yoga is a long-standing practice originating in India for holistic health~\cite{GARFINKEL2000125,griffith2013rig,ayush-yoga-info} and has been gaining popularity worldwide, with the UN resolution declaring June 21 as the International Day of Yoga~\cite{internationalyogaday}. Yoga integrates physical postures, breathing techniques, and meditative elements to support holistic well-being
via two key ways - exercise (\={A}SANA) and breathing techniques (\={P}R\={A}\d{N}\={A}Y\={A}MA). The practices, which we refer to as \emph{items}, play a fundamental role in cultivating Yoga's holistic benefits, positively influencing both the physical and mental well-being of practitioners. 
We consider two key challenges in wider adoption of Yoga - (1) getting authoritative information about Yoga ({\bf knowledge discovery}) and (2) personalizing and conducting Yoga practices regularly ({\bf personalization}).

On knowledge discovery, Yoga is practiced worldwide for health, but the knowledge behind it is scattered across instructional books, tradition-specific manuals, and videos that differ in vocabulary, detail, and language (original Sanskrit, transliterated, or translated names). So a learner has no easy way to ask a precise question. For example, Surya Namaskar (SN, meaning sun salutation), a widely practiced Yoga sequence, comprises 12 poses drawn from 9 unique asanas (postures) and is practiced in four known variants. A practitioner may want to know how to do the {\em Bhujangasana} - the cobra posture  (7th in SN) - and the correct associated breathing technique (inhale or exhale; answer: inhale). If she is having a back pain and wants to avoid exerting their back, she may want to know if it could still be done (answer: no).
Finally, if she has been doing SN for a week, the person may want to know how much time she has spent on it and on which day(s) did she not spent {\em enough time} on it relative to others (days as well as postures in SN)?

\begin{tcolorbox}[title= Overarching Goals, width=\columnwidth, box align=top, rounded corners, left=1mm, right=1mm]
Help people (1) discover Yoga knowledge, and (2) provide data-based personalized guidance to  keep them motivated to  practice regularly. 
\end{tcolorbox}

Further, despite health's broad appeal, personalized Yoga guidance remains difficult  at scale in contrast to other physical activities like running. 
Individualized guidance from trained Yoga instructors is often costly, unavailable, or difficult to sustain over time.
Yoga personalization is more than selecting exercises: a safe and effective regimen depends on goals, abilities, health constraints, experience, available time, daily condition, and evolving user preferences. It must also account for inter-dependencies among postures, transitions, breathing, sequencing, repetitions, and rest, since inappropriate recommendations or incorrect execution can reduce benefits and may aggravate existing conditions or cause injury~\cite{yogasafe,yogasafe1,yogasafe2}. These factors make Yoga personalization a multimodal, safety-aware, and human-centered AI decision-support problem rather than a standalone activity-recognition task. An effective system must sense practice reliably, interpret multimodal signals, recognize poses and transitions, estimate unsafe deviations, recommend suitable alternatives, and provide timely, non-invasive, and understandable feedback while respecting privacy, cultural variation, gender inclusivity, age-related needs, physiological conditions, user trust, and the role of human instructors.

\begin{tcolorbox}[title= What is New?, width=\columnwidth, box align=top, rounded corners, left=1mm, right=1mm]
{\bf Domain Characteristics}: consider posture,  breathing, and meditation together \\
{\bf  Challenges}:  handle concept variants,  linguistic ambiguities, modeling relationships \\
{\bf  AI Methods}: formal knowledge modeling, plan representation, perception, multimodal reasoning, group recommendation
 \\
{\bf Evaluation Methodology}: Metrics - consistency,  compare relative to individual or trainer (not others); {\em speed does not imply better performance}
\end{tcolorbox}

Finally, evaluating Yoga performance is unique in that criterion like speed, which works for other physical activities, does not imply good performance here. This is because a person doing Yoga fast may be ignoring  breathing requirement and hence, taking a shortcut.

In this blue sky paper, focusing on  two goals of knowledge discovery and data-driven personalization, and using SN as a case
study, we highlight domain characteristics, challenges, AI methods that may be relevant to solving the problem, raise awareness about unique evaluation criteria. We outline a multidisciplinary
approach that integrates ontology, wearable and vision-based
sensing, recommender systems, knowledge- and data- guided
personalization, and Human Computer Interface (HCI) to support scalable individualized
guidance, and provide resources (ontology, sensor data) that
researchers can use and contribute to. By treating Yoga personalization as a culturally grounded and safety-critical AI
application, this work highlights opportunities for responsible
systems that complement human instruction. Further details, resources, and preliminary results are available in~\cite{kumar2025,sensoredata-prkc-h546-26,snyo2026} and on the project website~\cite{y4all-snye-website}.
Our work is informed by the lead author's four-decades of experience in practicing Yoga regularly, preliminary work reported, and its development and usage together with practitioners in India (IIT-BHU's Student Activity Center) and US.

\section{Background and Related Work}

\subsection{Background - Yoga and Surya Namaskar (SN)}

Yoga has a large set of techniques to offer for a person’s holistic health, divided into eight branches: 
Y\={A}MA -- restraints, NIY\={A}MA -- observances, \={A}SANA -- posture or exercise, PR\={A}\d{N}\={A}Y\={A}MA -- breathing techniques, PRATY\={A}H\={A}RA -- sense withdrawal, DH\={A}RA\d{N}\={A} -- concentration, DHY\={A}NA -- meditation, SAM\={A}DHI -- enlightenment.
We will focus on two of them - exercise  and breathing techniques  - and refer to them as items belonging to the Yoga set. These two integral elements of traditional Yoga activities play a fundamental role in cultivating its holistic benefits, positively influencing both the physical and mental well-being of practitioners. The authoritative information about Yoga items we use is the Common Yoga Protocol (CYP), a PDF document released by India \cite{cyp2022}.

\begin{figure}[htbp]
    \centering
\begin{subfigure}[t]{0.48\textwidth}
        \centering
        \includegraphics[width=\textwidth]{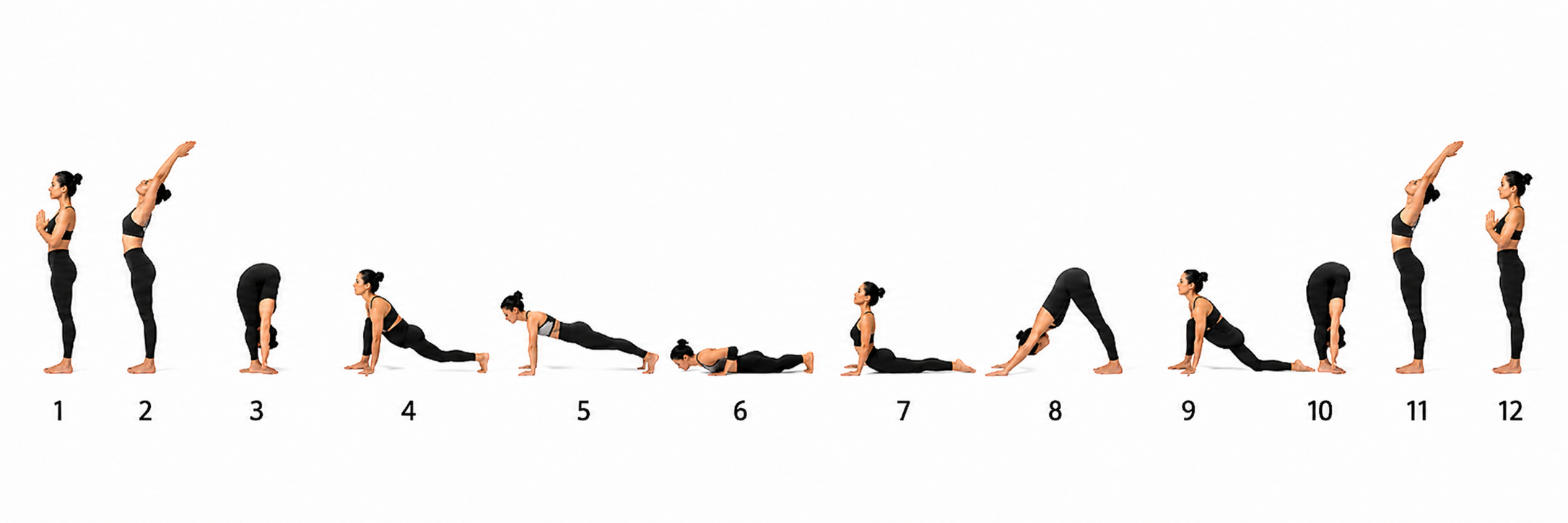}
        \caption{}

        \label{fig:sn-sivananda}
    \end{subfigure}
    \hfill
\begin{subfigure}[t]{0.48\textwidth}
        \centering
        \includegraphics[width=\textwidth]{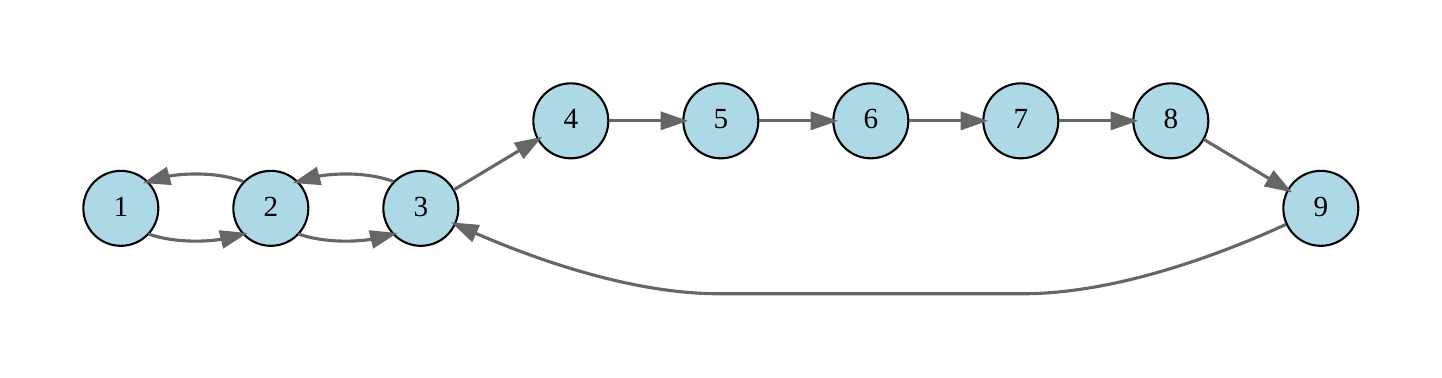}
        \caption{}
        \label{fig:sn-state-transition-siva}
    \end{subfigure}
    
    \caption{ \footnotesize SN postures following the Sivananda Yoga Vedanta Center tradition. (a) Pictorial flow of postures (credit: Generated using ChatGPT manually reviewed; SN information from ~\cite{sn-background}. (b) Schematic state-transition representation of the same sequence, where edge weights (optional) denote transition duration. Nodes 3/10, 2/11 and 1/12 are same asana, respectively.}
    \label{fig:sn-combined}
\end{figure}

\begin{figure*}[htbp]
    \centering
    \includegraphics[scale=0.58]{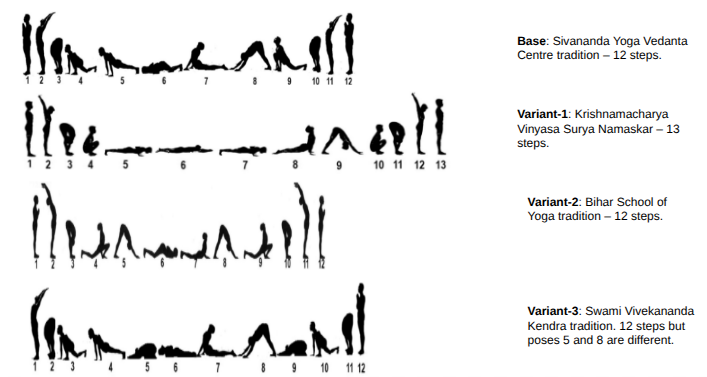} \caption{Pictorial representation of SN variations; taken from \cite{sn-background},}
    \label{fig:sn-variations}
\end{figure*}

Among Yoga practices, SN is considered a comprehensive set of choreographed poses that work on all parts of the body.
It is studied for its effects on strength and endurance~\citep{bhutkar2011sn}.
Figure~\ref{fig:sn-combined} shows an illustration of SN in the Sivananda Yoga tradition.  Here, it consists of 12 poses drawn from 9 unique asanas
(postures) and can be modeled as a state-transition diagram. There are other traditions of Yoga and this can create variants - Figure~\ref{fig:sn-variations} illustrates them. Note that even the number of poses vary (usually 12 v/s 13 in variant-1).

\subsection{Related Work - Recommendation}

Recommendation is a subfield of AI that studies methods and algorithms for identifying and presenting items most likely to match a user’s preferences, needs, or context~\cite{isinkaye2015recommendation}. Most traditional recommender systems are built around a single user: they learn what a user prefers, predict what they might like, and present suggestions tailored just for them. These systems work remarkably well in contexts where a person browses alone—shopping online, watching videos, or reading articles \cite{li2023-recentdevelopments-recommendersystems}. Recent research in the field has focused on more complex situations where a {\em set} of items is recommended to a person, or to a {\em set of} users, or both. For example, in \cite{ultra-team-group-reco}, the authors consider recommending a funding opportunity to a group of people, and in \cite{mealreco-nagpal2024novelapproachbalanceconvenience}, a set of food items is recommended to a user.
In the context of Yoga, it can be viewed as a group recommendation problem where a set of items is to be recommended to a user subject to the latter's constraints and preferences.

\subsection{Related Work - Exercise Personalization}
Prior work has studied exercise monitoring, adaptation, and recommendation for individuals~\cite{exercise-monitoring-survey,exercise-monitoring-survey-2} and groups such as seniors~\cite{exercise-balancing-seniors} and women~\cite{RANJBAR2026102730}. In Yoga, AI-assisted systems largely focus on pose detection, recognition, correction, and asana recommendation using OpenPose, MediaPipe, BlazePose, CNNs, LSTMs, transfer learning, and lightweight classifiers~\cite{yogahelp-hari,rajendran2023survey,yadav2022yognet,sunney2023real,a15110403,long2022development}. SN-specific work models it as a fixed 12-pose sequence and applies handcrafted features or ML classifiers for posture recognition~\cite{sn-background,10600695}, while recommendation methods use health conditions, benefits, and contraindications to support safety-aware asana selection~\cite{umrao2025machine}. 
However, personalized Yoga requires more than accurate pose recognition: systems must handle diverse bodies and contexts, remain non-invasive, be cost- and power-efficient, and address data management, sensing, and analytical challenges, as summarized in Table~\ref{tab:challenges}. Existing work still does not comprehensively integrate pose sensing, transition quality, breath synchronization, explainable correction, and recommendations for large sequential regimens such as SN, motivating an integrated AI-assisted framework for temporal progression, personalization, and feedback. Beyond SN, there are even fewer works that apply to Yoga.

\section{Knowledge Discovery}

\noindent {\bf Challenges} 
Yoga consists of many asanas and breathing guidelines, which we together refer to as items. 
Surya Namaskar (SN), a widely practiced yoga sequence, comprises 12 poses drawn from 9 unique asanas (postures) and is performed in four variants represented in our knowledge base (see Figure~\ref{fig:sn-variations}). Consolidating this information and making it available via an easy-to-query interface is the central challenge of Yoga discovery.

\noindent {\bf An Approach} 
We consolidated SN knowledge and created two resources to overcome the knowledge discovery problem. Note that this is  {\em only limited to SN}.

{\em SN Data Consolidation}
The SN pose details were compiled using two key references. (i) \emph{YogaHelp}~\cite{yogahelp-hari} offered technical insights into pose recognition, correctness assessment, and feedback mechanisms for SN. (ii) \emph{Insights on SN}~\cite{sn-background} provided the traditional background, school-based variations (e.g., BSY, Krishnamacharya, Sivananda), associated mantras, chakras, and pose naming conventions. The documented table can be found at ~\cite{kumar2025}
with pose names, mantras, sources, chakras, and cross-tradition annotations, enabling unified comparison across SN traditions while capturing variations in execution, naming, and spiritual aspects.

The first resource, SN Yoga Ontology (SN-YO), is an ontology capturing SN variations. 
 It is a modular ontology in the Web Ontology Language (OWL)~\citep{snyo2026}. Its central modeling decision separates an \texttt{Asana}, the identity of a posture, from a \texttt{Pose}, an \emph{occurrence} of that asana at a position in a sequence. This lets Pranamasana appear at positions 1 and 12 of a round and be recognized as the same posture across traditions. 
A pose links to its variant, asana, breathing phase, safety notes, and common errors, each error carrying a correction; \texttt{hasNextPose}, \texttt{repeatsPose}, and \texttt{hasInversePose} capture order, symmetric recurrence, and left/right pairing. The bundled version covers four variants (Sivananda, Krishnamacharya, Bihar School of Yoga, and Vivekananda Kendra) over 49 pose occurrences and 33 asanas, with 35 pose--error links, 34 corrections, and 24 asanas linked to pages of the Common Yoga Protocol (CYP)~\citep{cyp2022}. Labels are given in 28 languages: the six official United Nations (UN) languages and the 22 languages of the Eighth Schedule of the Constitution of India.

The second resource is  \textbf{SN-YE}, the Surya Namaskar Yoga Explorer: an ontology-powered tool that answers such questions from a knowledge graph rather than from free text. It runs contextual queries in the SPARQL Protocol and Resource Description Framework Query Language (SPARQL) over the Surya Namaskar Yoga Ontology (SN-YO) and returns retrieved facts alongside illustrations from the Common Yoga Protocol (CYP). A \emph{user view} offers pre-canned competency questions answered in any of 28 languages; a \emph{developer view} lets a large language model (LLM) translate free-form questions into SPARQL, or lets SPARQL be written directly. The model only plans the query, and every fact comes from local execution over the ontology. SN-YE is a static web page that runs entirely client-side, extensible to new asanas and Surya Namaskar variants by adding ontology modules, and can be embedded into any web application. \textbf{Demo Video:} \url{https://tinyurl.com/ai4s-sn-ye}, \textbf{Explorer Interface:} \url{https://ai4society.github.io/sn-ye/}

\begin{tcolorbox}[title= Starter Resources - Knowledge Discovery, width=\columnwidth, box align=top, rounded corners, left=1mm, right=1mm]
SN-Yoga Ontology (SN-YO)\cite{snyo2026}, SN-Yoga Explorer tool\cite{snye2026}

\end{tcolorbox}
 \section{Data-Driven Personalization}

\noindent {\bf Challenges} 
Using data for better decisions in the Yoga context brings challenges along data management, sensing and analysis. In the context of SN, 
Table~\ref{tab:personalization-challenge-summary} summarizes some of these challenges.

\begin{table*}[htbp]
\centering
\footnotesize
\caption{\label{tab:challenges} \footnotesize Summary of data, sensing, and analytical challenges for Yoga (SN) personalization.}
\label{tab:personalization-challenge-summary}
\begin{tabularx}{\textwidth}{@{} l l X @{}}
\toprule
\textbf{Category} & \textbf{Challenge} & \textbf{Summary} \\
\midrule
\multirow{4}{*}{Data}
 & Multimodality & Live sessions produce heterogeneous streams (video, IMU, pose CSVs); device noise and dropouts cause missing values, complicating synchronized collection. \\
 & Data labeling & Lack of multimodal annotation tools makes labeling largely manual and time-intensive. \\
 & Storage \& retrieval & Large multimodal datasets requires efficient storage and retrieval. \\
 & Synchronization & Accurate alignment across modalities and sources. \\
\cmidrule(l){2-3}
\multirow{4}{*}{Sensing}
 & Session Data & High-quality sensing is needed to reduce noise, missing data, and annotation errors. \\
 & Pose detection modality & Detect poses from images/videos and/or IMU; enabling robust fusion and real-time readiness. \\
 & Real-time guidance & Deliver low-latency, non-intrusive corrective cues during items. \\
 & SN representation & Represent SN sequences using graphs, timelines, or pose-transition models for alignment and analysis. \\
\cmidrule(l){2-3}
\multirow{4}{*}{Analytical}
 & Comparative feedback & Provide pose-level feedback using both relative (historical) and absolute (expert) comparisons. \\
 & Error modeling & Quantify pose error (deviation from ideal) and transition error (movement dynamics). \\
 & Recommendations & Suggest alternative poses and individualized progressions based on user constraints/preferences. \\
 & Evaluation metrics & Robust metrics for SN performance and learning progress. \\
\bottomrule
\end{tabularx}
\end{table*}

\begin{figure}
    \centering
    \includegraphics[scale=0.66]{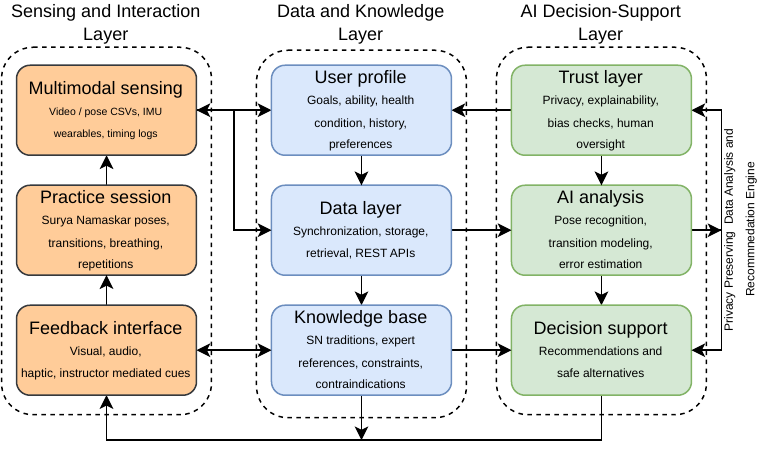}
    \caption{AI-assisted personalized Yoga pipeline for Surya Namaskar-based decision support. The pipeline integrates multimodal sensing, synchronized data management, user and expert knowledge, AI-based pose and transition analysis, safe recommendation, and feedback-driven longitudinal adaptation.
}
    \label{fig:ai_pipeline}
\end{figure}

\noindent {\bf An Approach} 
Figure~\ref{fig:ai_pipeline} summarizes an initial  AI-assisted personalized Yoga pipeline we have created. The system combines multimodal sensing and interaction, synchronized data and knowledge management, and AI-based decision support to analyze practice, recommend safe alternatives, and adapt feedback over time.

{\em Multi-modal Sensor Data Collection} In our setup, we used a customized wrist-worn sensor device (details available in \citealt{kumar2025}) with Bluetooth Low Energy (BLE) to capture Inertial Measurement Unit (IMU) readings during SN poses. A team member monitored the system and logged data in real time. Additionally, we employed an off-the-shelf TI Tag Sensor for parallel IMU measurements. All recordings were conducted during official yoga classes at IIT (BHU) SAC, under the supervision of a certified yoga instructor who guided the SN sequence step by step. The entire session was video-recorded to align each pose with the corresponding sensor data.

{\em Data Storage and Retrieval}
The dataset supports a hierarchical folder-based structure with three main categories: video, IMU sensor data, and pose estimation CSVs. Videos are organized by camera, IMU data by subject, and pose data by synchronized sessions, enabling modular indexing and analysis. Data access is supported via a RESTful API, allowing queries by camera ID, person ID, session, and modality, thus enabling scalable use in real-time streaming, offline analysis, and ML pipelines.

\begin{figure*}[t]
    \centering
    \captionsetup[subfigure]{font=footnotesize,skip=2pt}

\begin{subfigure}[t]{0.72\textwidth}
        \centering
        \includegraphics[width=\linewidth]{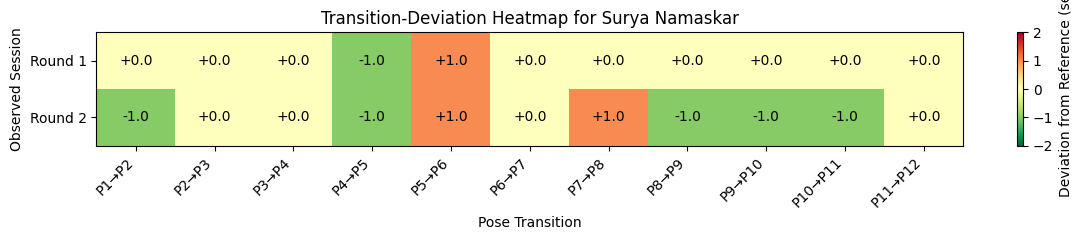}
        \caption{\footnotesize Transition-deviation heatmap for two observed Surya Namaskar rounds.}
        \label{fig:sn-heatmap}
    \end{subfigure}

    \vspace{0.8em}

\begin{subfigure}[t]{0.48\textwidth}
        \centering
        \includegraphics[width=\linewidth]{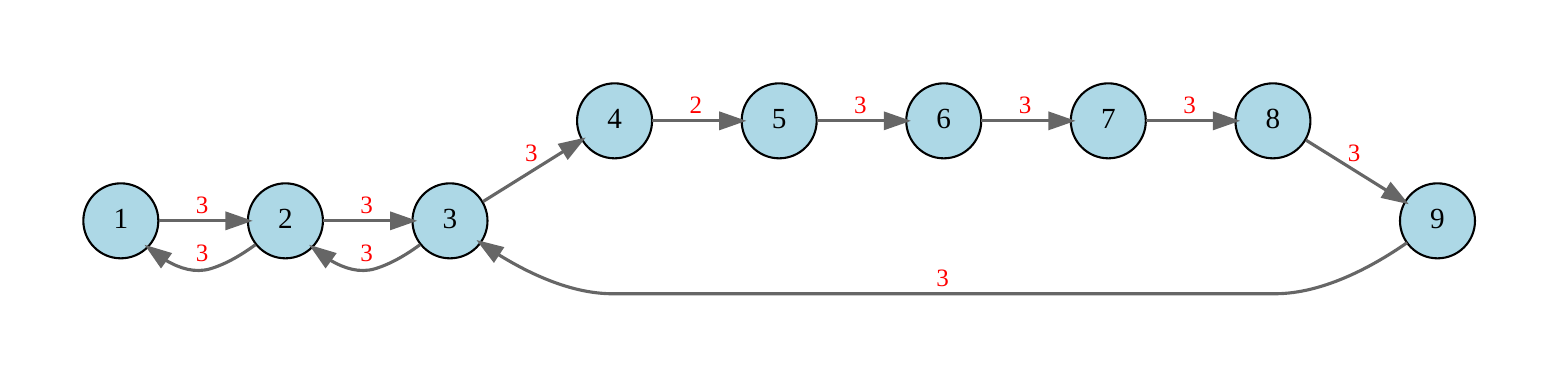}
        \caption{\footnotesize Weighted STG for Round-1; total time = 32 s.}
        \label{fig:sn-dag-r1}
    \end{subfigure}
    \hfill
\begin{subfigure}[t]{0.48\textwidth}
        \centering
        \includegraphics[width=\linewidth]{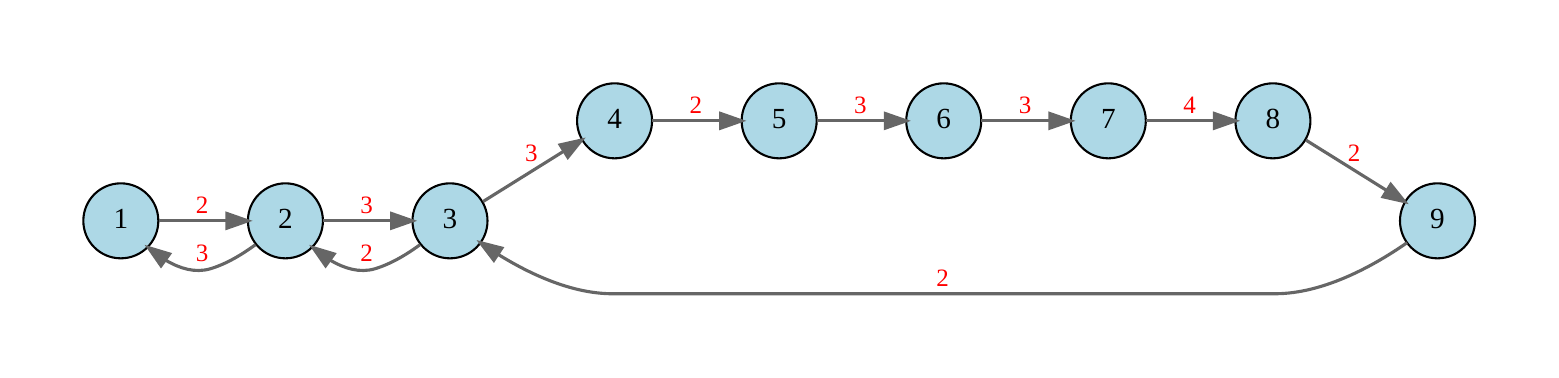}
        \caption{\footnotesize Weighted STG for Round-2; total time = 29 s.}
        \label{fig:sn-dag-r2}
    \end{subfigure}

    \caption{\footnotesize Transition-level analysis of Surya Namaskar practice. The heatmap summarizes deviations from a reference sequence, while the weighted state-transition graphs illustrate round-level timing patterns.}
    \label{fig:sn-session-analysis}
\end{figure*}

{\em Analysis: State-transition diagrams}
Our initial focus was on building the data collection and analysis pipeline, with analysis scoped to constructing a weighted state-transition graph (STG) of an SN session. As shown in Figure~\ref{fig:sn-session-analysis}, the weights denote time spent in pose transitions, enabling comparison between regimens and with the standard SN sequence Figure~\ref{fig:sn-state-transition-siva}. Further extensions will involve suggesting recommending one or more items, and finding best ways (e.g., modalities) to convey the feedback. 

\begin{figure*}
    \centering
    \includegraphics[scale=1.1]{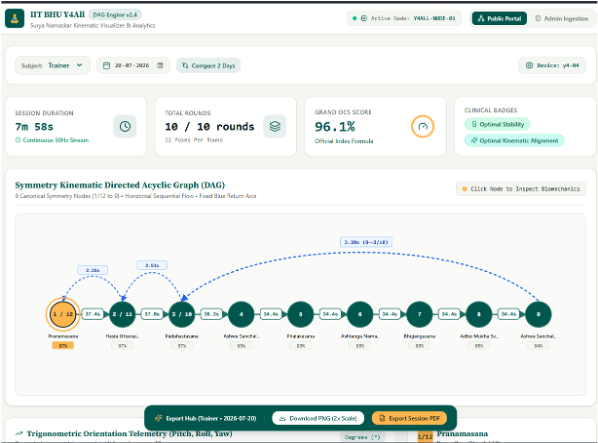}
    \caption{Providing feedback to user based on their SN session consisting of 10 rounds of SN (total 12 x 10 = 120 postures).
}
    \label{fig:performer-analysis-feedback}
\end{figure*}

The insight itself is provided via a personalized dashboard (Figure~\ref{fig:performer-analysis-feedback}) which can be  a mobile app or a website. 

\begin{tcolorbox}[title= Starter Resources - Sensor Data, width=\columnwidth, box align=top, rounded corners, left=1mm, right=1mm]
Wearable sensor dataset with motion signals from accelerometers, gyroscopes, and magnetometers from 21 participants for 35  days, 107 recording sessions, and 1,098 Surya Namaskar rounds \cite{sensoredata-prkc-h546-26}. 
\end{tcolorbox}

\noindent {\bf Starter Resources} We collected and provide dataset from wearable sensors  from participants performing SN at IIT-BHU. The data was recorded using Arduino Nano 33 BLE Sense devices and ESP32-C6 smartwatches, mainly worn on the right wrist. The dataset includes motion signals from accelerometers, gyroscopes, and magnetometers. Data was collected from 21 participants between 9 July and 9 September 2026, covering 35 collection days, 107 recording sessions, and 1,098 Surya Namaskar rounds \cite{sensoredata-prkc-h546-26}.

\section{Discussion }

In this section, we discuss opportunities to extend the preliminary work with key AI and supporting techniques.

\noindent \textbf{Modeling SN as Plan}
As we saw, Yoga sequences like SN,  combine structured postures with transitions, timing, repetitions, breathing coordination, and cross-tradition variation. They are, in fact,  {\em plans} studied in the field of automated planning, but where the plans are not generated by planners (from models or data) but provided from humans. However, as plans, techniques developed in that field \cite{Ghallab2004-planning}, including  {\em plan management \cite{plan-lifecycle}, adaptation and mixed-initiative planning} can be used to monitor and recommend updates.

\noindent \textbf{Personalized analysis and group recommendation.}
Beyond recording performance differences, the next step will be to analyze user-specific practice data for actionable personalization. This requires reliable ground-truth estimation, which can be obtained through annotated video-based pose marking or IMU-based activity recognition. The analysis should distinguish between \emph{pose errors}, which capture deviations from target postures, and \emph{transition errors}, which capture improper movement between consecutive poses. These errors can be compared against expert references and user history to track progress, identify recurring weaknesses, and recommend targeted corrections. Future recommendation methods may combine knowledge graphs to encode health conditions, constraints, and contraindications, with ML models that learn from live practice data. This can further support group recommendation, where suitable sets of Yoga items are suggested based on user goals and preferences, with evaluation following recommender-system best practices~\cite{eval-reco-system}.

\noindent \textbf{Efficient, privacy-aware sensing.}
Future sensing infrastructure should be accurate, low-cost, secure, privacy-preserving, and easy to deploy~\cite{trustrec}. A key direction is sensor subset selection, in which the system identifies the minimum set of sensors required to maintain reliable recognition and feedback. Multimodal data should also be managed through scalable storage and RESTful interfaces to support seamless collection, retrieval, and integration with downstream analytics.\\
$\noindent$ \textbf {Feedback and user interaction.}
The feedback interface should be non-invasive, intuitive, and actionable~\cite{choi2022design,qi2024bridging}. Corrective guidance can be delivered through haptic cues, visual overlays, error bars on images or videos, or a combination of modalities~\cite{exercise-monitoring-survey}. These feedback mechanisms should be evaluated with users to measure usability, correction effectiveness, learning improvement, and long-term adherence. The shown prototype, while useful, will not help a practitioner {\bf during their practice} as their gaze moves with asanas. Instead, an audio based feedback may be more actionable.

 \section{Conclusion}

This work envisions technology-assisted personalized Yoga as a pathway to accessible, adaptive, and inclusive wellness, which along the way, also reduces cost for individuals and society at large. It considers  two key challenges in wider adoption
of Yoga - (1) obtaining authoritative information about Yoga
(knowledge discovery) and (2) data-driven personalization for conducting Yoga practices regularly.
The current discussion was limited to SN but offers a glimpse of the large-scale ramifications.
By combining AI-driven feedback with user-centered design, one can support preventive health, broaden access to Yoga, and bridge traditional practice with modern delivery. However, responsible deployment is essential to protect privacy, reduce dataset bias, minimize environmental impact, and prevent over-reliance on technology. We position the system as a complement to human instruction, supporting individual well-being while respecting cultural (e.g.,  linguistic) preservation.

\section{Acknowledgments}
We thank Mr. Kush Pandey, Yoga Instructor at IIT-BHU's Student Activity Center (SAC), for sharing his expertise on Yoga and allowing us to measure the performance of volunteers. We thank Vivek Kumar, 
 Gaurav Gaikwad, 
Priya Gautam, Sriyog Holkar , Priyanshi Srivastava and 
Kushagra Baranwal for their help in development of the prototypes.
 We acknowledge funding of the VAIBHAV program for their partial support to Biplav Srivastava (visiting VAIBHAV fellow) and Hari Prabhat Gupta (hosting institute).

\bibliography{references,references_planning}

\end{document}